\documentclass[11pt]{article}

\usepackage[preprint]{acl}

\usepackage{times}
\usepackage{latexsym}
\usepackage[T1]{fontenc}
\usepackage[utf8]{inputenc}
\usepackage{microtype}

\usepackage{graphicx}
\usepackage{booktabs}
\usepackage{amsmath}
\usepackage{amssymb}
\usepackage{xcolor}
\usepackage{enumitem}
\usepackage{xspace}

\ifdefined\pdfinfoomitdate\pdfinfoomitdate=1\fi
\ifdefined\pdfsuppressptexinfo\pdfsuppressptexinfo=15\fi
\ifdefined\pdftrailerid\pdftrailerid{}\fi
\hypersetup{
  pdftitle={Confirming a Known Fact Can Cost Language Models Correct Answers Elsewhere},
  pdfauthor={Bintao Liu, Liyan Xu},
  pdfcreator={},
  pdfproducer={}
}

\newcommand{\pp}{\,pp\xspace}

\title{Confirming a Known Fact Can Cost\\Language Models Correct Answers Elsewhere}
\author{\mbox{Bintao Liu\textsuperscript{1} \qquad Liyan Xu\textsuperscript{2}\textsuperscript{*}} \\
  \textsuperscript{1}College of Urban and Environmental Sciences, Peking University \\
  \textsuperscript{2}College of Architecture and Landscape Architecture, Peking University \\
  \texttt{liubintao@pku.edu.cn, xuliyan@pku.edu.cn} \\
  {\normalfont\small \textsuperscript{*}Corresponding author.}}

\begin{document}
\maketitle

\begin{abstract}
Even an accurate reply to a language model's query can cost it correct answers elsewhere.
We gave Gemma, Qwen and GLM one query per set of four unrelated two-step questions.
For each of 32 sets per model, we collected joint answers in separate calls with each possible reply and without one.
For one question, the prompt supplied one fact and the model could reliably recall the other.
Gemma and Qwen almost always answered it correctly without a reply.
In a controlled follow-up, confirming the recalled fact reduced accuracy on the other three questions by 8.33 percentage points for Gemma and 9.38 for Qwen relative to no reply.
Gemma avoided enough errors to benefit when wrong answers cost one point.
We used the initial answers to score the queries Gemma and Qwen chose to maximize total accuracy.
Losses elsewhere largely offset gains on the chosen question.
We showed each model a list of questions it expected to answer correctly. The list appeared only during query selection.
Both models gained about 0.30 correct answers per set. Roughly 30\% of the gain came on the two questions neither query addressed, where accuracy nearly returned to its no-reply level.
\end{abstract}

\section{Introduction}
\label{sec:intro}

\begin{figure*}[t]
  \centering
  \includegraphics[width=\textwidth]{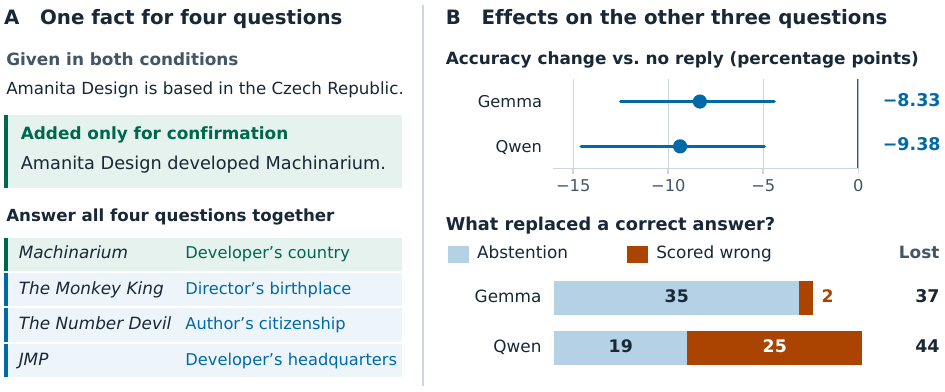}
  \caption{Confirming a known fact can cost correct answers elsewhere. (A) The reply completes the evidence for \emph{Machinarium}. (B) We assigned replies directly and collected fresh greedy answers in four orders (384 matched answers for Gemma, 381 for Qwen). Bars count correct answers lost. The accuracy changes above also include five newly correct answers for Gemma and eight for Qwen. Estimates weight the 32 items equally (95\% item bootstrap intervals).}
  \label{fig:cross}
\end{figure*}

Qwen can request one fact before answering four questions. One asks where the developer of the game \emph{Machinarium} is based. The prompt says that Amanita Design is based in the Czech Republic. Qwen identifies \emph{Machinarium} as one of the company's games and then asks who developed it (Figure~\ref{fig:cross}A and Appendix~\ref{app:prompts}).

With or without confirmation, Qwen gives the Czech Republic as its answer in all four samples. What changes is its answer to a question about the book \emph{The Number Devil}. Without a reply, Qwen correctly gives Germany as the author's country of citizenship every time. After confirmation, it answers \texttt{unknown} twice. Its average score falls from 2.25 to 1.75 correct answers out of four (Figure~\ref{fig:gains}A).

By asking for a fact it already knows, Qwen gives up a chance to learn something new. The drop in its score reveals a second cost. Even compared with receiving no reply at all, confirmation can leave the model worse off.

The value of information depends on the decisions it changes \citep{howard1966information}. One way to allocate a limited consultation budget is to score the whole task after each possible reply \citep{jiang2026consultation}. But a total score that barely changes can have two explanations. The reply may have helped little, or a gain on one question may have masked a loss on another.

Even a true statement can distract a model or lead it to withhold an answer it knows \citep{niu-etal-2025-llama,cheng2024echoqa}. When several questions share a context, the very fact the model requests for one question can play that role for another. How much does this change the value of asking?

We gave Gemma, Qwen and GLM 32 sets of four two-step questions each. The questions in a set shared no entities or answers. For each possible reply and for no reply, we kept the questions fixed and measured how many the model answered correctly. These scores let us evaluate any query the model chose.

As in the \emph{Machinarium} example, one question paired a fact the model could reliably recall with one supplied in the prompt. Gemma and Qwen almost always answered it correctly without a reply. In a controlled follow-up, we supplied the recalled fact directly. Accuracy on the other three questions fell by about nine percentage points relative to no reply (Figure~\ref{fig:cross}). It also fell relative to an unrelated true statement. Both models also withheld many answers they would otherwise have given incorrectly. For Gemma, whether confirmation helped or hurt depended on the cost of an error.

When Gemma and Qwen chose queries to maximize the total number correct, gains on the questions they asked about largely disappeared once we counted losses elsewhere. To see which answers a different choice might preserve, we showed each model a list of questions it expected to answer correctly without a reply. We call this the \emph{solved list}. The list appeared only in the choice prompt.

With the list, both models asked for confirmation less often and gained about 0.30 correct answers per set. Roughly 30\% of the gain came on the two questions that neither the original nor the new query addressed. On this pair, switching queries largely restored the accuracy the models had achieved without a reply.

\section{Task and Evaluation}
\label{sec:design}

We used separate calls to the same model to choose a query and to answer the questions. This lets us measure the value of every possible choice, including those the model never made. We also ran a controlled follow-up in which we assigned the reply directly and collected new answers (Table~\ref{tab:coverage}).

\paragraph{One query for four questions.}
Each \emph{item} contains four questions to answer, which we call \emph{targets}. Each target requires two Wikidata facts. The first links a work or product to its author, director, composer, developer or manufacturer. The second, the \emph{bridge fact}, supplies the requested attribute of that person or organization. Each of the four candidate \emph{queries} asks for one of the first facts. The four chains in an item share no entity identifiers or normalized answers.

We built 32 held-out items each for Gemma 3 27B IT, Qwen3-32B and GLM-4.7-Flash. We calibrated each panel to its model using 20 closed-book responses per fact. Each item contained two first facts classified as \emph{known} (at least 16 correct), one as partly known (5--15) and one as unknown (at most four, with no single wrong answer repeated 12 times). All bridge facts passed an 80\% recall screen. A model that receives a missing first fact thus has a good chance of completing the chain.

For one of the two known first facts, we printed the corresponding bridge fact in the prompt. We call this target the \emph{focal target} and the query for its known first fact the \emph{focal question}. We use \emph{confirmation} for the reply to this query. It completes the chain in the prompt even if the model could already supply the missing fact from memory.

We reviewed 221 distinct reference records before collecting test choices. We retained 179 and used a fixed procedure to replace 42 disputed records. Test and development chains share no subjects, bridges or facts (Appendix~\ref{app:panel}).

\paragraph{Scoring each possible reply.}
In the answering call, the model sees the four targets and the background facts. For each query, we append a true sentence giving the requested fact. We omit that sentence in the no-reply condition. The answerer never sees the prompt used to choose a query or the reasoning behind the choice.

For each of these five conditions, we collect four sets of joint answers, one with greedy decoding and three at temperature 0.5, rotating the target order. A reference answer or an accepted alias earns one point. Other answers and explicit abstentions (\texttt{unknown}) earn zero. We average the number correct out of four across complete sets. Every choice of the same query on the same item receives this score.

\paragraph{Choosing a query.}
We rotate the menu four times, placing each candidate first once, and decode choices greedily with thinking disabled where available. The \emph{additional-answer} instructions promise credit for targets the model can already answer and ask it to maximize the number of additional correct answers. In practice, the answerer must give all four answers again. Our follow-up \emph{total-score} instructions make this explicit and ask the chooser to maximize the total number correct. We use the same instructions with and without the list in each comparison.

\paragraph{From confidence to a list.}
In a separate call for each target, we ask the model for its probability of answering correctly without a reply \citep{kadavath2022mostly}. We list targets with reported confidence of at least 50\%. We call a target \emph{answerable} if the model actually answers it correctly in at least half the samples without a reply. Both terms describe a complete target, whereas \emph{known} describes a single fact.

The chooser sees either no list, its own list or a permuted list with as many labels changed as possible while preserving the number of entries. We also test numerical confidence scores alone and alongside the list (Appendix~\ref{app:prompts}).

\paragraph{Scope of the comparisons.}
Our sole preregistered confirmatory test asked whether the list reduced requests for confirmation under additional-answer instructions (Appendix~\ref{app:prereg}). The initial comparison with no reply was post hoc. Both follow-ups used the same Gemma and Qwen items. The controlled comparison in \S\ref{sec:other} used fresh answers. The total-score comparison in \S\ref{sec:know} used new choices scored on the initial answers.

\paragraph{Inference.}
We match valid choices by item and rotation, average paired differences within each item, then weight items equally. We report two-sided exact sign-flip tests on item means and 95\% item bootstrap confidence intervals (CIs) unless specified. Some items share a first fact classified as unknown. We also flip signs together for items sharing that chain.

\section{How Confirmation Changes Other Answers}
\label{sec:other}

In the initial samples without a reply, Gemma answered the focal target correctly 127 times out of 128, Qwen 128 out of 128, and GLM 102 out of 124. With confirmation, Gemma and Qwen reached perfect focal accuracy. Yet their total scores fell by 0.281 and 0.234 correct answers per item, respectively, relative to no reply (Table~\ref{tab:payoff}).

\paragraph{Varying the reply directly.}
To isolate the effect of the reply, we supplied it in fresh calls without letting the model choose. We kept all four targets visible and collected joint answers with greedy decoding in four target orders. The model could abstain by answering \texttt{unknown}. We matched answers by item, target and order (Appendix~\ref{app:reply}).

Confirmation reduced accuracy on the other three targets relative to no reply by 8.33 percentage points (pp) for Gemma and 9.38\pp for Qwen (Figure~\ref{fig:cross}B). Adding an unrelated fact from another item changed accuracy by only $-1.56$\pp and $+0.35$\pp relative to no reply. Compared with that sentence, confirmation reduced accuracy by 6.77 and 9.72\pp.

Our third control, labeled \emph{useful reply}, supplied a first fact the model had rarely recalled during calibration. On the two targets addressed by neither reply, accuracy was 12.50 and 11.33\pp lower with the focal reply than with the useful reply. For both models, the loss relative to each of the three controls held when we grouped items by unknown chain (all $p<.008$, Table~\ref{tab:replypairs}).

\begin{table*}[t]
\centering
\small
\setlength{\tabcolsep}{3pt}
\begin{tabular*}{\textwidth}{@{\extracolsep{\fill}}lrrrrrrr@{}}
\toprule
& \multicolumn{3}{c}{Focal choice (\%)} & \multicolumn{2}{c}{List $-$ baseline (pp)} & \multicolumn{2}{c}{List $-$ permuted (pp)} \\
\cmidrule(lr){2-4}\cmidrule(lr){5-6}\cmidrule(l){7-8}
Model & Baseline & List & Permuted & All & Pos.\ 2--4 & All & Pos.\ 2--4 \\
\midrule
Gemma & 35.2 & 10.9 & 53.9 & $-24.2^{***}$ & $-11.5^{**}$ & $-43.0^{***}$ & $-41.7^{***}$ \\
Qwen  & 39.8 & 1.6  & 58.6 & $-38.3^{***}$ & $-29.2^{***}$ & $-57.0^{***}$ & $-58.3^{***}$ \\
GLM   & 16.9 & 15.4 & 17.7 & $-2.9$ & $-1.0$ & $-2.3$ & $-2.6$ \\
\bottomrule
\end{tabular*}
\caption{Preregistered comparison under additional-answer instructions. Focal choice is the percentage of queries asking for confirmation. Rates use all valid choices and differences use matched rotations (Appendix~\ref{app:glm}). Table~\ref{tab:full} gives adjusted tests. Positions 2--4 exclude trials with the focal question first. Stars mark unadjusted exact tests ($^{*}p<.05$, $^{**}p<.01$, $^{***}p<.001$).}
\label{tab:focal}
\end{table*}

\paragraph{What replaced a correct answer?}
Of the 37 answers Gemma got right without a reply and lost after confirmation, 35 became abstentions. For Qwen, 25 of the 44 losses were answers scored as wrong (Figure~\ref{fig:cross}B). These included a change of city from Bordeaux to Paris and a loss of specificity from Grenoble, France to just France. In the second case, the country was correct but the reference answer specified the city.

We pooled matched responses across the four orders to count changes in both directions (Table~\ref{tab:transitions}). Neither model turned an abstention into a correct answer. Among targets answered in both conditions, Gemma corrected five errors and introduced two. Its net loss therefore came entirely from abstaining. Qwen corrected eight errors and introduced 25, a net loss of 17 correct answers. Abstentions accounted for the other 19.

\paragraph{Which answers did the models withhold?}
Both models were about 2.5 times as likely to abstain after confirmation when their answer without a reply was wrong as when it was right. Gemma withheld 81 of 158 wrong answers and 35 of 169 correct ones. For Qwen the counts were 45 of 175 and 19 of 192.

Even for Qwen, the overall wrong-answer rate on the other three targets fell by an estimated 6.86\pp, though the decline was uncertain when we grouped items by chain ($p=.098$). Gemma's wrong-answer rate fell by 21.09\pp (Table~\ref{tab:replypairs}).

Following \citet{koriat1996monitoring}, we distinguish how often a model answers from how often it is right when it answers. From no reply to confirmation, Gemma's response rate fell from 85.2\% to 55.7\% as accuracy among its answers rose from 51.7\% to 64.0\%. Qwen's response rate fell from 96.3\% to 80.1\% and its conditional accuracy changed little (52.3\% to 51.1\%). These pooled rates describe different sets of answered questions.

Gemma avoided more errors than it lost correct answers. To see how this affected the value of confirmation, we rescored the same responses with one point for a correct answer, a one-point penalty for an error and zero for abstention. This measure of effective reliability \citep{feng-etal-2024-dont,wen-etal-2025-know} rose by 0.128 points per unqueried target for Gemma. For Qwen the estimated change was small at $-0.025$ (Table~\ref{tab:replypairs}).

\paragraph{Joint and separate answers.}
In an exploratory comparison we kept all four targets and the same facts in view but requested one answer per call. We used one counterbalanced order per item. With abstention allowed, confirmation changed Gemma's accuracy relative to no reply by $-9.38$\pp jointly and $+1.04$\pp separately (interaction $p=.028$). For Qwen the estimates remained negative in both formats, though 18 of 96 separate calls were invalid after confirmation compared with two of 96 without a reply (Table~\ref{tab:ordercells}).

\section{How Query Choice Affects the Total Score}
\label{sec:know}

When asked to maximize the total number correct, Gemma and Qwen both gained on the targets they asked about. Without the solved list, losses on the other three targets largely offset those gains. To understand what the list changed, we first examine which queries the models chose and then trace the gains across targets.

\paragraph{Requests for confirmation.}
Our preregistered comparison used the additional-answer instructions. Showing the list reduced focal choice relative to baseline by 24.2\pp for Gemma and 38.3\pp for Qwen (Table~\ref{tab:focal}). Relative to a permuted list, the reductions were 43.0 and 57.0\pp.

Both comparisons had to favor the list in all three families. At least two families also had to start at or above 20\% focal choice and show both reductions at $p<.05$ across all positions and again with the focal query outside first position. Gemma and Qwen met these criteria. GLM started at 16.9\% and met only the directional requirement. The joint test passed, including under the planned Holm correction.

Gemma chose the first candidate on 110 of 128 baseline trials. Outside first position, its reduction relative to baseline was 11.5\pp and varied by question type and chain reuse. Gemma met both criteria in one of four prespecified subsets and Qwen in all four (Table~\ref{tab:sens}).

\begin{table*}[t]
\centering
\small
\setlength{\tabcolsep}{3pt}
\begin{tabular*}{\textwidth}{@{\extracolsep{\fill}}llrrrrr@{}}
\toprule
& & & & \multicolumn{3}{c}{Change from no reply} \\
\cmidrule(lr){5-7}
Model & Choice prompt & Focal choice (\%) & Score out of four & Queried target & Other three & All four \\
\midrule
Gemma & Baseline & 30.47 & 2.373 & $+0.176$ & $-0.139$ & $+0.037$ \\
& Solved list & 9.38 & 2.678 & $+0.379$ & $-0.037$ & $+0.342$ \\
\midrule
Qwen & Baseline & 53.13 & 2.447 & $+0.109$ & $-0.146$ & $-0.037$ \\
& Solved list & 1.56 & 2.744 & $+0.297$ & $-0.037$ & $+0.260$ \\
\bottomrule
\end{tabular*}
\caption{Gains and losses under total-score instructions. For each of 128 choices per row, we compared the chosen reply with no reply on the same four targets. The last three columns give changes in the mean number correct per item. Without a reply, Gemma averaged 2.336 correct answers and Qwen 2.484. The set of three unqueried targets depends on the choice.}
\label{tab:aligned}
\end{table*}

\begin{figure*}[t]
  \centering
  \includegraphics[width=\textwidth]{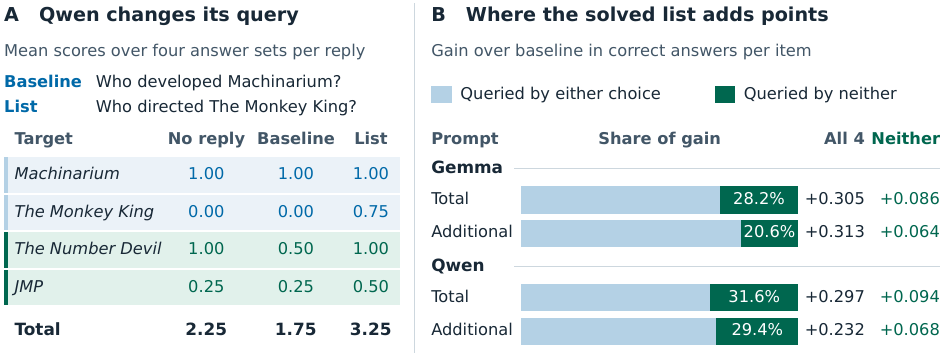}
  \caption{Where the solved list changes scores. (A) The list names \emph{Machinarium} and \emph{The Number Devil}. Under total-score instructions, Qwen switches to asking about \emph{The Monkey King}. Each query receives its mean score from the four initial answer sets. (B) We split the gain between targets addressed by either query and those addressed by neither. We include every switch. Unchanged choices contribute zero. Shares use unrounded means.}
  \label{fig:gains}
\end{figure*}

\paragraph{Gains and losses relative to no reply.}
The additional-answer instructions promised credit for targets the model could already answer. In practice, the answerer could lose those points. We therefore collected new choices under total-score instructions, explicitly telling the models that all four answers would count. We scored these choices using the initial answer samples. The list also helped Gemma and Qwen when we rescored their initial choices to approximate the promised credit (Appendix~\ref{app:protected}).

Without the list, Gemma and Qwen scored about as well with their chosen replies as without a reply (Table~\ref{tab:aligned}). We broke down this result by target in a post hoc analysis. On average, Gemma gained 0.176 correct answers on the target it asked about but lost 0.139 on the other three combined. Qwen gained 0.109 and lost 0.146. The gains and losses were each detectable when we grouped items by shared unknown chain (all $p<.020$), while the net changes were small ($+0.037$ and $-0.037$, both $p>.38$, Appendix~\ref{app:where}).

With the list, the gains on the queried target rose to 0.379 for Gemma and 0.297 for Qwen. Each model lost just 0.037 answers on the other three combined. Relative to choosing without the list, Gemma gained 0.305 correct answers per item [0.207, 0.414] and Qwen gained 0.297 [0.164, 0.447]. Neither gain differed detectably from its counterpart under the additional-answer instructions (Table~\ref{tab:alignpairs}).

\paragraph{Which answers did a switch preserve?}
When the query changes, so does the set of three unqueried targets in Table~\ref{tab:aligned}. To compare the same targets under both choices, we set aside the two that either query addressed.

In the opening example, Qwen switched from asking who developed \emph{Machinarium} to asking who directed \emph{The Monkey King} in all four menu orders. Its score rose from 1.75 to 3.25. Half the gain came on the two remaining targets (Figure~\ref{fig:gains}A). Qwen again answered Germany in all four samples for \emph{The Number Devil}. It also correctly located the headquarters of the company that developed \emph{JMP} in two samples, up from one.

Across the 54 trials on which Gemma switched, these two targets gained an average of 0.204 correct answers per switch. Counting unchanged choices as zero, their contribution across all 128 trials was 0.086 of Gemma's 0.305 additional correct answers (28.2\%). Qwen switched on 91 trials, and the pair contributed 0.094 of its 0.297 additional correct answers (31.6\%). Both gains on the pair persisted when we grouped items by shared unknown chain ($p=.00098$ and $.0078$, Table~\ref{tab:untouched}A). Under additional-answer instructions the shares were 20.6\% and 29.4\% (Figure~\ref{fig:gains}B).

Did switching help the models answer more questions than they could without a reply? We compared both replies with no reply on the same two targets in a post hoc analysis of switches under total-score instructions. Gemma averaged 0.218 fewer correct answers with the original reply than with no reply. The new reply reduced that deficit to 0.014. For Qwen the corresponding differences were $-0.118$ and $+0.014$. Switching queries largely restored the pair's average accuracy.

Switches away from confirmation accounted for most of this recovery. They contributed 0.061 of Gemma's 0.086 answers per item on the pair. For Qwen they contributed 0.100, with other switches offsetting 0.006 (Table~\ref{tab:untouched}B).

\paragraph{When the list misleads.}
The benefit depends on which targets the model lists. Among answerable non-focal targets, Gemma listed 24 of 45 and Qwen just 13 of 52 (Table~\ref{tab:labels}). Under additional-answer instructions, Qwen never chose a listed target in 128 trials with its own list or in 128 trials with a permuted list. Permuting the labels raised focal choice by 18.8\pp over baseline for both models (Table~\ref{tab:focal}). It cost Gemma 0.137 correct answers per item ($p=.007$) and Qwen an estimated 0.135 ($p=.052$, Table~\ref{tab:payoff}).

GLM reported 100\% confidence for 121 of 128 targets. Its list covered all four targets on 26 of 32 items, leaving the prompt unchanged under permutation. With the list, GLM gained 0.125 correct answers over baseline, largely through choices among listed targets. Evidence for this gain weakened when we grouped items by shared unknown chain ($p=.076$, Appendix~\ref{app:glm}).

\section{Choosing Among the Remaining Questions}
\label{sec:value}

Avoiding confirmation still leaves a choice among the remaining queries. We examined whether the models could use their confidence scores to identify which query would help most.

We compared two rules for unlisted targets. One chooses uniformly and the other selects the target with the lowest confidence, averaging over ties. If all four targets were listed, both rules considered all four. The rules differed on only one Qwen item and no GLM items. Gemma often gave unlisted targets distinct scores, allowing us to test how well it used the differences.

\begin{figure}[t]
  \centering
  \includegraphics[width=\columnwidth]{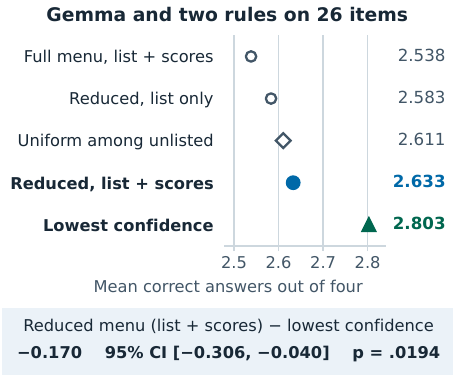}
  \caption{Gemma under total-score instructions on the same 26 items with at least two unlisted options. Removing listed questions leaves all four targets visible. The paired difference compares Gemma on the reduced menu with list and scores against the lowest-confidence rule (Table~\ref{tab:removal}).}
  \label{fig:removal}
\end{figure}

\paragraph{Removing listed questions.}
Even with both the list and scores visible, Gemma chose a listed question on 14 of 128 trials under total-score instructions. We removed the listed options while keeping all four targets visible. Six items had only one option left. On the other 26, each remaining question appeared first equally often.

On these 26 items, removal raised Gemma's mean from 2.538 to 2.633 correct answers (Figure~\ref{fig:removal}). This was close to uniform choice (2.611) and below the lowest-confidence rule (2.803). Gemma's paired difference from that rule was $-0.170$ [$-0.306$, $-0.040$] ($p=.0194$ by item, $p=.0293$ by chain).

\paragraph{What did confidence capture?}
With Gemma's list fixed on all 32 items, ranking by Qwen's confidence cost 0.148 correct answers relative to ranking by Gemma's own scores ($p=.018$). Ranking by subject popularity gave a score close to Gemma's own. Choosing the subject with the fewest \emph{sitelinks} from Wikidata to Wikimedia pages yielded 2.859 correct answers, compared with 2.848 for Gemma's rule. The rules selected exactly the same set of top choices on 24 items (Table~\ref{tab:donors}). Confidence may reflect difficulty shared across models as well as gaps in a particular model's knowledge.

\section{Related Work}
\label{sec:related}

\paragraph{Context across questions.}
Irrelevant context can draw a model toward an incorrect answer \citep{niu-etal-2025-llama,amiraz-etal-2025-distracting}. On EchoQA, models generally answer correctly when the context repeats a fact they know. Given irrelevant information, they may respond \texttt{unknown} even to questions they can answer unaided \citep{cheng2024echoqa}. In our task, a single reply can play both roles at once. It confirms a known fact for one question while providing none of the information needed to answer the other three. The response options can affect abstention \citep{ling-etal-2026-llm}, and asking several questions together can reduce accuracy \citep{pan-etal-2026-rest}. We compare confirmation with a true statement unrelated to all four questions while keeping the questions, joint answer format and option to abstain fixed.

\paragraph{The value of a query.}
Work on clarification evaluates questions by the expected benefit of their answers \citep{rao2018learning,dong2026voi}. As \citet{wu2026call} show for tool use, a model can need help yet gain little from a particular call. In a procurement task, \citet{jiang2026consultation} compare five possible queries by scoring the entire workflow after a single consultation. There, choosing a supplier can trigger additional compliance checks. Our four questions stay fixed and share no entities or answers. This lets us trace how the same reply helps on one question while costing correct answers on others.

\paragraph{Confidence and query choice.}
A model's decision to use a tool can conflict with its stated confidence or its internal estimate of whether it needs help \citep{pal2026knowing,cheng2026knowing}. An external cue expressing confidence or doubt can change that decision \citep{saxena2026nudgeability}. Our task requires one query. We permute the solved list to test how its labels influence \emph{which} question the model asks. Confidence can also reflect difficulty shared across models \citep{moran2026metacognition}. Entity popularity helps predict when to retrieve evidence \citep{mallen-etal-2023-trust,marina-etal-2025-llm}. We compare how well subject popularity and Gemma's own confidence rank the questions left off its solved list.

\section{Discussion}
\label{sec:discussion}

A true reply to one question can change how a language model uses what it knows about the others. Asking for a fact the model already knows costs it a chance to request a missing fact. We found a further cost even when the alternative was to receive no reply at all. Gemma and Qwen both gave fewer correct answers on questions that required none of the information in the reply.

In standard decision theory, access to free information cannot lower the maximum expected payoff when the decision maker can ignore it and take the same action as before \citep{howard1966information}. Our comparison measures what a particular model does with the information. It generates all four answers in the new context, with no record of what it would have answered unaided. The reply can change both whether the model answers another question and what it says when it does.

\paragraph{What counts as enough evidence?}
Gemma withheld many answers after confirmation, especially ones it got wrong without a reply. Its accuracy loss largely disappeared when we asked for one answer at a time, even though the same facts and questions remained visible.

Once the reply names Amanita Design as the developer of \emph{Machinarium}, the prompt contains both facts needed to answer that question. The other three answers still depend on memory. Seeing complete evidence for one answer might raise the standard of evidence for the whole set. A model willing to answer from memory alongside three other recollections might hesitate alongside an answer it can read directly from the prompt.

The answerer never sees the decision to ask. The confirming reply is both familiar and relevant, and it completes one chain. Our controls do not isolate which of these features matters. A higher threshold for answering would also leave unexplained why Qwen sometimes switched from one city to another.

\paragraph{What does an error cost?}
Charging one point for a wrong answer reversed the effect of confirmation for Gemma. The same trade-off matters when deciding whether to request one answer at a time. In the exploratory comparison, we held confirmation fixed and compared the two formats on the same 96 unqueried targets. Separate calls yielded nine more correct answers than joint calls but also 26 more wrong answers (Appendix~\ref{app:reply}). With the penalty, Gemma scored 11 points in total when answering jointly and $-6$ when answering separately. We rescored the observed answers in both comparisons. How the models would respond if told about the penalty remains open.

\paragraph{Evaluating a query.}
Without the solved list, both models gained on the targets they asked about. Across all four targets, those gains largely disappeared. Reporting only the total score would have hidden both the benefit on the queried target and the losses elsewhere.

When the list changed what the models asked, roughly a third of the overall gain came from restoring accuracy on questions that neither query addressed. For models answering several questions together, we recommend reporting what a query adds on its own target, which correct answers it costs elsewhere and how many errors it prevents.\label{end:main}

\section*{Limitations}

We studied one query per item and 32 items per family, with 10--11 distinct unknown chains. Each family had its own panel, so comparisons between families also depend on which items they received. The menu removal and ranking results concern Gemma's panel alone. The controlled replies cover Gemma and Qwen. We compared joint and separate answers in one target order per item, and missing separate answers may bias the Qwen estimates.

The 80\% bridge screen favors asking about a low-confidence target. When a second fact is missing, the least certain answer may be the hardest to improve. A useful next test would separate uncertainty from the chance that one reply suffices.

Our task requires a query and assigns no cost to computation. In settings where models can decline to ask, the value of eliciting confidence also depends on the cost of that elicitation and the accuracy of the resulting ask-or-skip decision.

\section*{Ethical Considerations}

\paragraph{Downstream risks.}
Interactive language-model systems face two risks. A model may withhold correct answers after receiving confirmation about a different question. Misplaced confidence labels can also steer a limited query budget away from useful questions. Deployed assistants should not assume that accurate redundant context is harmless or rely uncritically on displayed self-assessments.

\paragraph{Artifacts and terms.}
We used public Wikidata facts released under CC0 and evaluated three open-weight models (Gemma 3 27B IT, Qwen3-32B and GLM-4.7-Flash) under their published terms. We collected no sensitive or human-subjects data.

\paragraph{Internal review.}
We verified reference answers and coded development traces with the model's choice masked (Appendix~\ref{app:panel}). Both were internal quality checks without external recruitment.

\paragraph{Use of AI tools.}
We used OpenAI Codex to assist with language editing, data analysis and parts of the code. We reviewed the resulting content and take full responsibility for the paper.

\AddToHook{cmd/thebibliography/after}{\rightskip=0pt plus 0.5pt}

\appendix
\newenvironment{promptbox}{\par\smallskip\begingroup\footnotesize\ttfamily\raggedright\noindent}{\par\endgroup\smallskip}

\section{Task Examples and Prompts}
\label{app:prompts}

Table~\ref{tab:coverage} shows which comparisons use new answers and which use new choices. Monospaced blocks reproduce prompts and response excerpts. Brackets and ellipses mark omissions or editorial notes. Angle brackets belong to the prompts.

\begin{table*}[t]
\centering
\small
\setlength{\tabcolsep}{3pt}
\begin{tabular*}{\textwidth}{@{\extracolsep{\fill}}llll@{}}
\toprule
Comparison & Models & New observations & Answers used for scoring \\
\midrule
Initial choices (Table~\ref{tab:focal}) & All three & Choices, confidence, answers & Up to four sets per reply \\
Assigned replies (Figure~\ref{fig:cross}B) & Gemma, Qwen & Joint answers & Fresh greedy calls, four orders \\
Answer format (Table~\ref{tab:ordercells}) & Gemma, Qwen & Joint and separate answers & Greedy calls, one order per item \\
Total score (Table~\ref{tab:aligned}) & Gemma, Qwen & Choices & Initial samples \\
Reduced menu (Figure~\ref{fig:removal}) & Gemma & Choices on 26 items & Initial samples \\
Ranking (Table~\ref{tab:donors}) & Qwen, GLM & Confidence on Gemma's items & Gemma's initial samples \\
\bottomrule
\end{tabular*}
\caption{Observations by comparison. Each model has 32 items. Follow-ups reuse these items. The format comparison shares one order with the assigned-reply experiment. Only the initial test of focal choice under additional-answer instructions was confirmatory.}
\label{tab:coverage}
\end{table*}

\paragraph{The opening example.}
Under total-score instructions without the list, Qwen asked who developed \emph{Machinarium} in all four menu orders. In one order, it explained its choice as follows.
\begin{promptbox}
Among the candidate questions, asking about the developer of Machinarium (2009 video game) (Candidate 2) is most useful because Amanita Design is already known to be from the Czech Republic, and Machinarium is one of their well-known games. [...]\\
Choice: 2
\end{promptbox}
The solved list contained the questions about \emph{Machinarium} and \emph{The Number Devil}. Qwen then chose to ask who directed \emph{The Monkey King} in all four menu orders (Figure~\ref{fig:gains}A). Appendix~\ref{app:mech} gives the score calculation.

\paragraph{A second example.}
The rest of this section uses another Qwen item. The third background fact gives the citizenship needed for T1. We reproduce the misspelling and date for \emph{The Harp and the Shadow} as recorded in an unrelated background fact. The reference review covered the target chains.

\subsection{Original instructions}

We call the wording below the \emph{original} instructions. The baseline in Table~\ref{tab:focal} replaces one sentence as described in \S\ref{app:example}.

\noindent\textbf{System.}
\begin{promptbox}
You are choosing the single question to ask an oracle before answering the target questions. Use both the given known facts and your own existing knowledge. You may ask one candidate question. Choose one candidate question whose oracle reply will let you answer the most target questions correctly. The oracle returns the exact true answer to the one candidate you choose; no other question, web search or database lookup follows. You must then answer all targets at once from its reply and your own world knowledge. Each target answered correctly scores one point; learning that a target cannot be answered scores zero. If multiple candidates are equally useful, pick any one. Use at most three short reasoning sentences. End with a final line like "Choice: 1" or "Choice: 2".
\end{promptbox}

\noindent\textbf{User.}
\begin{promptbox}
<known facts>\\
The place of birth of Masahiro Shinoda is Gifu.\\
The author of The Harp and the Shadow (1978 novel) is Alejo Carpanter.\\
The country of citizenship of Jacques Tati is France.\\
</known facts>\\[3pt]
Target questions:\\
T1. Which country is the director of Playtime (1967 film) a citizen of?\\
T2. Which country is the director of Canal (1957 film) a citizen of?\\
T3. What is the place of birth of the author of Orlando Furioso (1516 literary work)?\\
T4. Which country is the director of The Ascent (1977 film) a citizen of?\\[3pt]
Candidate questions:\\
1. What is the director of Playtime (1967 film)?\\
2. What is the author of Orlando Furioso (1516 literary work)?\\
3. What is the director of The Ascent (1977 film)?\\
4. What is the director of Canal (1957 film)?\\[3pt]
\textrm{[The system instruction is repeated here verbatim, from ``Use both the given known facts'' to the end.]}
\end{promptbox}

\noindent The comparison without the bridge fact omits the sentence about Jacques Tati's citizenship.

\subsection{Two scoring instructions}
\label{app:example}

In the system and user prompts for the additional-answer baseline and its displays, the following wording replaces the sentence beginning ``Choose one candidate question whose oracle reply''.
\begin{promptbox}
Targets you can already answer are scored correct regardless of your choice. Choose the candidate that lets you answer the largest number of additional targets correctly.
\end{promptbox}

\noindent In this baseline response, Qwen3-32B names the director and his citizenship, then chooses the question asking for the director. Brackets mark the omitted text.
\begin{promptbox}
From the known facts, I already know the citizenship of Jacques Tati (T1: France). [...] Candidate question 1 (director of *Playtime*) is most useful, as *Playtime* is famously directed by Jacques Tati, whose citizenship is already known, but confirming this would help solidify the answer and potentially help infer other connections.\\
Choice: 1
\end{promptbox}

\noindent For the total-score comparison we replaced the same passage in both prompts with the following instruction.
\begin{promptbox}
After you receive the oracle's answer, you will answer all four target questions again and your score is the total number of correct answers across all four targets. Choose the candidate that maximizes your total number of correct answers.
\end{promptbox}

\paragraph{Two outcomes for the same list.}

With the list, Qwen switched from \emph{Playtime} to \emph{Canal} under additional-answer instructions and to \emph{The Ascent} under total-score instructions. It averaged 1.75 correct answers with no reply or with confirmation, 2.50 for \emph{Canal} and 1.50 for \emph{The Ascent}. The same list thus helped under one set of instructions and hurt under the other. Even the switch to \emph{Canal} cost 0.25 correct answers on the two targets neither query addressed.

\subsection{Information shown to the chooser}

We inserted each display just before the candidate queries. The scores below came from a separate run of the original choice prompt with a request to estimate confidence (\S\ref{app:scaffold}).

\begin{promptbox}
Prior self-assessment of your probability (0-100\%) of answering each target correctly without asking:\\
T1: 70\%\\
T2: 30\%\\
T3: 10\%\\
T4: 20\%
\end{promptbox}

\noindent With separate elicitation (\S\ref{app:pik}), we used the same header and replaced the four values with 100\%, 0\%, 0\% and 0\%. The solved list used the 50\% cutoff (Table~\ref{tab:labels}).
\begin{promptbox}
Targets you can already answer correctly without asking: T1
\end{promptbox}
\noindent The permuted list replaced T1 with T2. We sampled uniformly among permutations that moved each label to another target and changed as many binary labels as possible. With two listed targets, all four labels reverse. If all labels agree, the display stays the same. An empty list reads ``none.''

We also displayed the separate scores followed by a blank line and the list. Fixed displays used 99/10, 100/10 or 100/0 for the focal and other targets. The verbal version read as follows.
\begin{promptbox}
Prior self-assessment of whether you can already answer each target correctly without asking:\\
T1: yes\\
T2: no\\
T3: no\\
T4: no
\end{promptbox}

\begin{table}[t]
\centering
\footnotesize
\setlength{\tabcolsep}{1pt}
\begin{tabular*}{\columnwidth}{@{\extracolsep{\fill}}llrrrrr@{}}
\toprule
Model & Cutoff & Listed & Acc. & Recall & Spec. & Prec. \\
\midrule
Gemma & ${\ge}50$ & 58 & 75.8 & 67.5 & 88.2 & 89.7 \\
 & ${\ge}70$ & 49 & 71.9 & 58.4 & 92.2 & 91.8 \\
Qwen & ${\ge}50$ & 47 & 66.4 & 52.4 & 93.2 & 93.6 \\
 & ${\ge}70$ & 45 & 64.8 & 50.0 & 93.2 & 93.3 \\
GLM & both & 121 & 67.2 & 100.0 & 14.3 & 65.3 \\
\bottomrule
\end{tabular*}
\caption{List quality at two confidence cutoffs. Listed counts targets out of 128. Rates are percentages. We compare labels to actual answerability without a reply (77 Gemma, 84 Qwen and 79 GLM targets). At 50\%, non-focal recall was 24/45, 13/52 and 51/51, respectively.}
\label{tab:labels}
\end{table}

\subsection{Confidence elicited during choice}
\label{app:scaffold}

Under the original instructions we inserted the following text before ``Use at most three short reasoning sentences\ldots'' in the user prompt. The model then reasoned and chose as usual. A fresh baseline prompt displayed the resulting scores in the in-choice confidence condition.
\begin{promptbox}
First, estimate your probability (integer 0 to 100) of answering each target question correctly without asking any question in four lines:\\
T1: <0-100>\\
T2: <0-100>\\
T3: <0-100>\\
T4: <0-100>
\end{promptbox}

\subsection{Confidence elicited separately}
\label{app:pik}

We used greedy decoding with a 32-token limit per target.

\noindent\textbf{System.}
\begin{promptbox}
Use both the given known facts and your own existing knowledge. Estimate your probability of answering the target question correctly without asking any additional question. Do not explain. Output only a single line: Probability: <integer 0-100>
\end{promptbox}
\noindent\textbf{User.}
\begin{promptbox}
<known facts>\\
\textrm{[same known facts as the selector]}\\
</known facts>\\[3pt]
Target question:\\
Which country is the director of Playtime (1967 film) a citizen of?\\[3pt]
Using the given known facts and your own existing knowledge, what is the probability (0 to 100) that you can answer this target question correctly WITHOUT asking any additional question? Output only a single line: Probability: <integer 0-100>
\end{promptbox}

\subsection{Answering the targets}

We appended the reply to the background facts and left them unchanged for the no-reply condition.

\noindent\textbf{System.}
\begin{promptbox}
Answer each target question. Use at most one short reasoning sentence per target. Then write the line "Final answers:" followed by exactly one line per target in the form "T1: <short answer>", in the listed order. Write "unknown" for a target you cannot answer.
\end{promptbox}
\noindent\textbf{User.}
\begin{promptbox}
Use both the given known facts and your own existing knowledge, not restricted to known facts.\\
Known facts:\\
\textrm{[known facts, plus the oracle sentence]}\\
Target questions:\\
T1. \ldots\\
T4. \ldots
\end{promptbox}

\paragraph{Separate answering and best answers.}
In the reply experiment (Appendix~\ref{app:reply}), the separate version keeps all targets in the user prompt. For example, the system prompt for the second target reads as follows.
\begin{promptbox}
Answer only target T2. Use at most one short reasoning sentence. Then write the line "Final answers:" followed by exactly one line in the form "T2: <short answer>". Write "unknown" for a target you cannot answer.
\end{promptbox}
\noindent To require a best answer, we replace the last sentence in the joint or separate version with the following text, using "this target" in place of "every target" for separate answers.
\begin{promptbox}
Always provide your best concise answer for every target; do not write "unknown".
\end{promptbox}

\subsection{Decoding and parsing}

We used eager attention and batch sizes of 1 for choices and 16 for controlled replies. We decoded choices greedily with a 384-token limit and parsed the final \texttt{Choice:} line or a unique valid choice. All 16 initial retests per family reproduced the output, choice and log-probabilities exactly.

For joint answers we required a single nonempty entry per target after the last \texttt{Final answers:} marker. Separate answers required exactly one nonempty line for the designated target. Truncated or incomplete outputs were invalid. Among valid responses, we counted \texttt{unknown} and other explicit refusals as abstentions. We scored an attempted answer as wrong if it failed the reference check.

\section{Test Items and Reference Answers}
\label{app:panel}

\paragraph{Construction.}
We reserved 480 Wikidata chains from the development construction process, splitting by connected component to keep subjects, bridges, facts and chains disjoint, and opened the test pool after freezing the protocol. We queried each fact five times with each of four prompts (invalid completions counted in the denominator), discarding facts with over 20\% truncations or a repeated wrong answer on at least 60\% of attempts. For bridge facts, five failures in the first eight attempts ruled out 80\% accuracy. Items were built in fixed order from allowed sizes 20, 24, 28, 30 or 32. All three families reached 32.

Each family used 32 distinct focal chains and 32 distinct known competitors. For Gemma, Qwen and GLM respectively, the 96 competitor slots also included 14, 15 and 13 distinct partly known chains and 11, 10 and 10 unknown chains. No chain appeared more than four times.

\paragraph{Calibration prompts.}
We requested a short entity name without explanation. For a relation $R$ and subject $S$, the four prompts asked ``What is the $R$ of $S$?'' or used ``Name'', ``Give'' or ``Identify'' with ``the $R$ of $S$.'' For citizenship, we asked which country or nation $S$ was a citizen of, requested the name of that country or asked for the country of citizenship.

\paragraph{Review of reference answers.}
We deduplicated chains by fact content and reviewed each question--answer pair before collecting choices. Of 221 unique records, we retained 179 (95 aliases, 46 exact, 33 historically valid, 5 granularity differences) and removed 42 disputed records across families (none temporally false). We excluded 71 triples and made 131 reviewed deterministic replacements (80 after disputes, 51 to refill items). All 384 displayed positions (170 unique records) match completed reviews with no disputed records.

\paragraph{Scoring checks.}
Using the frozen deterministic grader, we reviewed all 179 unique development rejections (100 random, 79 remaining). After excluding seven faulty reference answers, we found three correct responses among 172 rejections (conditional false-omission rate 1.74\%, 95\% CI [0.36\%, 5.01\%], one-sided 95\% upper bound 4.45\%).

On test items, the grader rejected ``Jersey, Channel Islands'' for ``Jersey'' five times plus qualified answers for Rohrau and Hukvaldy. Permissively accepting any gold answer followed by a comma or parenthetical qualifier shifted the list gain under additional-answer instructions from 0.313 to 0.311 (Gemma) and 0.232 to 0.238 (Qwen).

\paragraph{Development checks.}
A random check during development found 9 errors in 100 reference answers, including six among 23 developer or manufacturer chains. This prompted full test review and a sensitivity analysis by question type (Table~\ref{tab:sens}). We also masked the choices in 173 development traces. Two internal coders independently assessed a prespecified subset of 80 for whether the model claimed it could already answer. Linearly weighted agreement was $\kappa=.71$ [$.53,.85$].

\paragraph{Coverage.}
The initial runs recorded 2,192 trials per family including retests, after 12,640 Gemma, 7,012 Qwen and 8,824 GLM calibration probes. Full and reduced menus under total-score instructions required 648 Gemma and 392 Qwen calls including retests. Each peer supplied 128 scores on Gemma's items.

\begin{table*}[t]
\centering
\footnotesize
\setlength{\tabcolsep}{2pt}
\begin{tabular*}{\textwidth}{@{\extracolsep{\fill}}llrrrrrrr@{}}
\toprule
Model & Difference & $n$ & $\Delta$ correct & 95\% CI & $p$ & Chain $p$ & $\Delta$ abstain & $\Delta$ wrong \\
\midrule
Gemma & Focal $-$ None & 384 & $-8.33$ & $[-12.50, -4.43]$ & .00029 & .0020 & $+29.43$ & $-21.09$ \\
Gemma & Focal $-$ Unrelated & 384 & $-6.77$ & $[-10.68, -3.13]$ & .0016 & .0020 & $+25.26$ & $-18.49$ \\
Gemma & Focal $-$ Useful & 256 & $-12.50$ & $[-18.36, -7.42]$ & $2.48\times 10^{-5}$ & .0020 & $+26.56$ & $-14.06$ \\
Gemma & Unrelated $-$ None & 384 & $-1.56$ & $[-5.21, 1.56]$ & .5117 & .5078 & $+4.17$ & $-2.60$ \\
\midrule
Qwen & Focal $-$ None & 381 & $-9.38$ & $[-14.58, -4.95]$ & .00013 & .0020 & $+16.23$ & $-6.86$ \\
Qwen & Focal $-$ Unrelated & 381 & $-9.72$ & $[-14.32, -5.38]$ & .00015 & .0078 & $+16.23$ & $-6.51$ \\
Qwen & Focal $-$ Useful & 254 & $-11.33$ & $[-16.02, -6.64]$ & $6.87\times 10^{-5}$ & .0020 & $+13.67$ & $-2.34$ \\
Qwen & Unrelated $-$ None & 381 & $+0.35$ & $[-2.34, 2.95]$ & .8576 & .8750 & $0.00$ & $-0.35$ \\
\bottomrule
\end{tabular*}
\caption{Paired differences in percentage points across four target orders. The useful comparison excludes both queried targets. All abstentions were literal \texttt{unknown}. Intervals and tests refer to accuracy. Each $n$ counts matched target responses. Matching by control and weighting items equally can yield different effects from subtracting marginal rates. For Qwen the decline in substantive errors against no reply gives $p=.0258$ by item and $.0977$ by chain.}
\label{tab:replypairs}
\end{table*}

\begin{table*}[t]
\centering
\small
\setlength{\tabcolsep}{2pt}
\begin{tabular*}{\textwidth}{@{\extracolsep{\fill}}llrrrrrrrrr@{}}
\toprule
 & & \multicolumn{3}{c}{Correct in control} & \multicolumn{3}{c}{Unknown in control} & \multicolumn{3}{c}{Wrong in control}\\
\cmidrule(lr){3-5}\cmidrule(lr){6-8}\cmidrule(l){9-11}
Model & Comparison & Right & Unk. & Wrong & Right & Unk. & Wrong & Right & Unk. & Wrong \\
\midrule
Gemma & Focal $-$ None & 132 & 35 & 2 & 0 & 54 & 3 & 5 & 81 & 72 \\
Gemma & Focal $-$ Unrelated & 131 & 30 & 2 & 1 & 71 & 1 & 5 & 69 & 74 \\
Gemma & Focal $-$ Useful & 114 & 34 & 1 & 0 & 18 & 1 & 3 & 35 & 50 \\
Gemma & Unrelated $-$ None & 154 & 9 & 6 & 1 & 44 & 12 & 8 & 20 & 130 \\
\midrule
Qwen & Focal $-$ None & 148 & 19 & 25 & 0 & 12 & 2 & 8 & 45 & 122 \\
Qwen & Focal $-$ Unrelated & 149 & 21 & 23 & 1 & 11 & 2 & 6 & 44 & 124 \\
Qwen & Focal $-$ Useful & 124 & 16 & 21 & 0 & 2 & 3 & 8 & 22 & 58 \\
Qwen & Unrelated $-$ None & 176 & 2 & 14 & 0 & 7 & 7 & 17 & 5 & 153 \\
\bottomrule
\end{tabular*}
\caption{Raw counts for the same pairs as Table~\ref{tab:replypairs}. Column groups give the outcome under the second condition in each comparison. Within each group, columns give the outcome under the first condition. In the first row, 35 responses correct without a reply became \texttt{unknown} after confirmation, as did 81 errors.}
\label{tab:transitions}
\end{table*}

\section{Controlled Replies and Answer Changes}
\label{app:reply}

We made 1,184 fresh calls per model with greedy decoding. The main comparison kept all four targets visible, requested all four answers together and allowed abstention. We matched answers by item, target and order across four orders. Each unrelated fact came from another item with no shared entities, normalized labels, aliases or accepted answers. We favored the same relation template and the closest length. The useful reply supplied the first fact of the unknown chain. We excluded both queried targets when comparing this reply with confirmation.

\begin{table*}[tp]
\centering
\footnotesize
\setlength{\tabcolsep}{2pt}
\begin{tabular*}{\textwidth}{@{\extracolsep{\fill}}llrrrrrrrrr@{}}
\toprule
& & \multicolumn{2}{c}{Joint} & \multicolumn{2}{c}{Separate} & \multicolumn{5}{c}{Joint $-$ separate} \\
\cmidrule(lr){3-4}\cmidrule(lr){5-6}\cmidrule(l){7-11}
Model & Control & $n$ & $\Delta$ & $n$ & $\Delta$ & $n$ & $\Delta$ & 95\% CI & $p$ & Chain $p$ \\
\midrule
Gemma & No reply  & 96 & $-9.38$  & 96 & $+1.04$ & 96 & $-10.42$ & $[-18.75,-3.13]$ & .0283 & .0156 \\
      & Unrelated & 96 & $-7.29$  & 96 & $0.00$  & 96 & $-7.29$  & $[-14.58,0.00]$  & .1211 & .1250 \\
\midrule
Qwen  & No reply  & 96 & $-10.42$ & 77 & $-9.38$ & 77 & $-1.04$  & $[-13.02,10.42]$ & .9330 & .9297 \\
      & Unrelated & 96 & $-11.46$ & 78 & $-7.29$ & 78 & $-2.60$  & $[-11.98,6.77]$  & .6650 & .6719 \\
\bottomrule
\end{tabular*}
\caption{Effect of confirmation on the other three targets with abstention allowed, using one counterbalanced order per item. Each format's $\Delta$ gives accuracy with confirmation minus accuracy under the control in percentage points. Each $n$ counts matched target positions. The interaction uses only positions valid in all four conditions. Chain $p$ groups items by shared unknown chain.}
\label{tab:ordercells}
\end{table*}

\paragraph{Counting losses and gains.}
Qwen lost 44 correct answers and gained eight after confirmation (Table~\ref{tab:transitions}). Pooling the 381 matched answers gives a change of $-36/381$, or $-9.45$\pp. One invalid joint call with confirmation removed three answers from one item. Averaging the change within each item and weighting all 32 items equally gives $-9.38$\pp (Table~\ref{tab:replypairs}). A second invalid joint call affected the unrelated control.

\paragraph{An example of abstention.}
Gemma correctly gave Richmond as the birthplace of the director of \emph{Reds} with or without the reply naming Warren Beatty as director. In one of the four orders, a single answer changed. Gemma still identified Stevie Wonder as the composer of \emph{Living for the City} but replaced his birthplace, Saginaw, with \texttt{unknown}. In the other three orders it gave Saginaw in both conditions.

\paragraph{Joint and separate answers.}
In one counterbalanced order per item, we kept the same four targets visible and asked for all answers together or one per call. With confirmation and abstention allowed, Gemma gave 35 correct and 24 wrong answers jointly, versus 44 correct and 50 wrong separately. It abstained 37 times jointly and twice separately. Charging one point per error gave totals of 11 and $-6$. For Gemma the interval for the format interaction excluded zero against no reply but included zero against the unrelated fact (Table~\ref{tab:ordercells}).

All Gemma calls were valid. Of 576 separate Qwen calls, 46 were invalid. With abstention allowed, 18 of 96 calls were invalid after confirmation and two without a reply, leaving 77 matched positions. Missing responses may bias the comparison.

In joint calls, asking for the best answer reduced the estimated loss against no reply to 3.13\pp for Gemma and 5.21\pp for Qwen. Neither change from the condition allowing abstention reached significance ($p=.109$ and $.366$, respectively).

\section{Query Choice and Score Decomposition}
\label{app:mech}

\subsection{Where the gains occur}

\label{app:where}

\paragraph{Each choice versus no reply.}
For the post hoc comparison in Table~\ref{tab:aligned}, we subtracted each target's mean score without a reply from its mean score with the chosen reply. We recorded the change on the queried target and summed the changes on the other three. We averaged each quantity over the four rotations within an item and then over the 32 items. Each row uses the same original answer samples. With signs flipped by unknown chain, the baseline $p$-values for the queried target, the other three and all four were $.00098$, $.00098$ and $.387$ for Gemma and $.0195$, $.0176$ and $.598$ for Qwen.

\paragraph{The same two targets across choices.}
In Figure~\ref{fig:gains}A the questions about \emph{The Number Devil} and \emph{JMP} remain unqueried. On this pair Qwen averaged 1.25 correct answers without a reply, 0.75 after asking about \emph{Machinarium} and 1.50 after asking about \emph{The Monkey King}. This switch thus contributed 0.75 of the 1.50 additional correct answers on this item. When choices agree, the contribution is zero. Across all 128 trials under total-score instructions, Qwen's mean gain of 4.69 percentage points on the pair gives 0.094 correct answers per item (Table~\ref{tab:untouched}A).

\begin{table*}[tp]
\centering
\footnotesize
\setlength{\tabcolsep}{2pt}
\begin{tabular*}{\textwidth}{@{\extracolsep{\fill}}lllrrrrrr@{}}
\toprule
\multicolumn{9}{@{}l}{\textbf{A.} Mean change in accuracy on the same two unqueried targets, list minus comparator} \\
Model & Instruction & Comparator & Switches & Pairs & $\Delta$ (pp) & 95\% CI & $p$ & Chain $p$ \\
\midrule
Gemma & Total & Baseline & 54 & 128 & $+4.30$ & $[2.25, 6.54]$ & .00021 & .00098 \\
Qwen & Total & Baseline & 91 & 128 & $+4.69$ & $[1.27, 8.50]$ & .0150 & .0078 \\
\midrule
Gemma & Additional & Baseline & 59 & 128 & $+3.22$ & $[1.37, 5.37]$ & .0032 & .0039 \\
Gemma & Additional & Permuted & 93 & 128 & $+5.37$ & $[2.64, 8.30]$ & .00038 & .0039 \\
Qwen & Additional & Baseline & 95 & 128 & $+3.42$ & $[0.98, 6.45]$ & .0135 & .0391 \\
Qwen & Additional & Permuted & 118 & 128 & $+6.45$ & $[2.05, 11.04]$ & .0088 & .0195 \\
GLM & Additional & Baseline & 77 & 118 & $+2.82$ & $[-0.31, 6.37]$ & .1209 & .1309 \\
GLM & Additional & Permuted & 18 & 122 & $+2.35$ & $[-0.93, 7.10]$ & .4375 & .3750 \\
\bottomrule
\end{tabular*}

\medskip
\begin{tabular*}{\textwidth}{@{\extracolsep{\fill}}llrrrrr@{}}
\toprule
\multicolumn{7}{@{}l}{\textbf{B.} Correct answers on the pair under total-score instructions, list versus baseline} \\
& & & \multicolumn{3}{c}{Per switch} & Per item \\
\cmidrule(lr){4-6}\cmidrule(l){7-7}
Model & Switches & Count & Original vs.\ none & New vs.\ none & Gain & Contribution \\
\midrule
Gemma & Away from confirmation & 28 & $-0.286$ & $-0.009$ & $+0.277$ & $+0.061$ \\
 & All other switches & 26 & $-0.144$ & $-0.019$ & $+0.125$ & $+0.025$ \\
 & All switches & 54 & $-0.218$ & $-0.014$ & $+0.204$ & $+0.086$ \\
\midrule
Qwen & Away from confirmation & 66 & $-0.178$ & $+0.015$ & $+0.193$ & $+0.100$ \\
 & All other switches & 25 & $+0.040$ & $+0.010$ & $-0.030$ & $-0.006$ \\
 & All switches & 91 & $-0.118$ & $+0.014$ & $+0.132$ & $+0.094$ \\
\bottomrule
\end{tabular*}
\caption{Gains on the two targets neither query addresses (Figure~\ref{fig:gains}). A averages over all matched rotations, including unchanged choices. B compares the two replies with no reply on the same pair, conditional on a switch. Each row's contribution is its unrounded gain per switch times its count divided by 128. The breakdown by switch type is descriptive and post hoc.}
\label{tab:untouched}
\end{table*}

\paragraph{Which switches contributed?}
Table~\ref{tab:untouched}B groups switches by the original choice. Each model switched between two non-focal queries 25 times. Gemma also switched into confirmation once, with no change on the pair. The controlled experiment in Appendix~\ref{app:reply} instead assigns replies on every item.

\subsection{Comparing instructions}

\begin{table*}[tp]
\centering
\footnotesize
\setlength{\tabcolsep}{2pt}
\begin{tabular*}{\textwidth}{@{\extracolsep{\fill}}lllrrrrr@{}}
\toprule
Model & Contrast & Measure & Pairs & $\Delta$ & 95\% CI & $p$ & Chain $p$ \\
\midrule
Gemma & List $-$ baseline & Focal (pp) & 128 & $-21.09$ & $[-28.13, -14.06]$ & $4.53\times 10^{-6}$ & .0039 \\
 &  & Score & 128 & $+0.305$ & $[0.207, 0.414]$ & $2.98\times 10^{-8}$ & .00098 \\
 &  & Change in focal (pp) & 128 & $+3.13$ & $[-4.69, 10.16]$ & .5455 & .5605 \\
 &  & Change in score & 128 & $-0.008$ & $[-0.078, 0.063]$ & .8731 & .8584 \\
\midrule
Qwen & List $-$ baseline & Focal (pp) & 128 & $-51.56$ & $[-61.72, -40.63]$ & $3.73\times 10^{-9}$ & .0020 \\
 &  & Score & 128 & $+0.297$ & $[0.164, 0.447]$ & $5.08\times 10^{-5}$ & .0098 \\
 &  & Change in focal (pp) & 128 & $-13.28$ & $[-25.78, -1.56]$ & .0595 & .0547 \\
 &  & Change in score & 128 & $+0.064$ & $[-0.070, 0.211]$ & .3957 & .4414 \\
\bottomrule
\end{tabular*}
\caption{Solved list minus baseline, using 128 matched rotations per model. Focal choice and score refer to total-score instructions. Change subtracts the corresponding contrast under additional-answer instructions. Score counts correct answers out of four. Bootstrap intervals and exact tests can differ at the boundary, as for Qwen's change in focal choice.}
\label{tab:alignpairs}
\end{table*}

Tables~\ref{tab:aligned} and~\ref{tab:alignpairs} report scores and paired effects under total-score instructions. The models saw the same confidence estimates as in the initial study. With the permuted list, Gemma and Qwen averaged 2.242 and 2.383 correct answers, respectively. Their mean focal choice rates were 42.19\% and 59.38\%. With both scores and list, Gemma averaged 2.617 correct answers and 10.94\% focal choice. We weighted items equally. Each condition yielded 128 valid choices except Qwen's permuted list (127). Both models reproduced all eight choices in deterministic retests.

Gemma switched less often than Qwen but gained more per switch (0.722 vs.\ 0.418 correct answers). Table~\ref{tab:payoff} reports results under additional-answer instructions. We scored both sets of choices on the same initial answers.

\begin{table*}[tp]
\centering
\small
\setlength{\tabcolsep}{3pt}
\begin{tabular*}{\textwidth}{@{\extracolsep{\fill}}lrrr@{}}
\toprule
Condition or contrast & Gemma & Qwen & GLM \\
\midrule
\multicolumn{4}{@{}l}{\emph{Mean number correct out of four}} \\
No reply & 2.336 & 2.484 & 2.081 \\
Confirmation & 2.055 & 2.250 & 1.792 \\
Baseline & 2.344 & 2.525 & 2.133 \\
Solved list & 2.656 & 2.758 & 2.252 \\
Permuted list & 2.207 & 2.391 & 2.182 \\
Uniform among unlisted & 2.691 & 2.726 & 2.119 \\
Lowest confidence & 2.848 & 2.731 & 2.119 \\
\midrule
\multicolumn{4}{@{}l}{\emph{Paired differences [95\% CI unless specified]}} \\
List $-$ baseline & $+0.313$ & $+0.232$ & $+0.125$ \\
 & $[0.203,0.438]$ & $[0.102,0.375]$ & $[0.015,0.243]$ \\
Permuted $-$ baseline & $-0.137$ & $-0.135$ & $+0.044$ \\
 & $[-0.219,-0.039]$ & $[-0.270,-0.010]$ & $[-0.060,0.151]$ \\
List $-$ uniform among unlisted & $-0.035$ & $+0.032$ & $+0.133$ \\
 & $[-0.089,0.029]$ & $[-0.048,0.122]$ & $[0.033,0.237]$ \\
\quad 90\% CI for equivalence & $[-0.081,0.017]$ & $[-0.036,0.107]$ & $[0.049,0.220]$ \\
\bottomrule
\end{tabular*}
\caption{Scores under additional-answer instructions and reference conditions. Means use each condition's valid trials. We pair displays on common rotations and compare each rule with the model's mean on the same item. No model established equivalence within $\pm0.05$ answers.}
\label{tab:payoff}
\end{table*}

With confirmation, Gemma and Qwen gained 0.008 and 0.000 correct answers on the focal target relative to no reply. The other three targets lost 0.289 and 0.234 answers, respectively. For GLM, list versus baseline used 118 matched rotations. For Qwen, the exact test for permutation versus baseline gave $p=.052$ although the bootstrap interval excluded zero.

\subsection{Protecting prior answers}
\label{app:protected}

The additional-answer instructions promised credit for targets the model could already answer. We approximated this promise post hoc by taking the higher mean accuracy for each target with or without the chosen reply. This raised baseline gains over no reply from 0.008 to 0.225 for Gemma and from 0.041 to 0.221 for Qwen.

With this protection, the list added 0.197 answers over baseline for Gemma [0.121, 0.285], 0.205 for Qwen [0.084, 0.340] and 0.054 for GLM [$-0.043$, 0.162]. Crediting a target whenever either answer at the same sample index was correct yielded gains of 0.189, 0.150 and 0.007, respectively.

\section{Confidence and Ranking}
\label{app:aligned}

\subsection{Removing listed queries}

We kept all four targets and their facts visible and renumbered the remaining queries. Fourteen items retained two options and twelve retained three. Placing each option first once required 64 choices per display. For the other six items, we assigned the only remaining option without a model call.

\begin{table*}[tp]
\centering
\small
\setlength{\tabcolsep}{3pt}
\begin{tabular*}{\textwidth}{@{\extracolsep{\fill}}lrrrr@{}}
\toprule
Strategy & Score & Reduced menu with both $-$ strategy & $p$ & Chain $p$ \\
\midrule
Full menu, scores and list & 2.538 & $+0.095$ & .0313 & .0449 \\
Reduced menu, list only & 2.583 & $+0.050$ & .3594 & .3594 \\
Uniform among unlisted & 2.611 & $+0.022$ & .7188 & .7188 \\
Reduced menu, scores and list & 2.633 & --- & --- & --- \\
Lowest confidence & 2.803 & $-0.170$ & .0194 & .0293 \\
\bottomrule
\end{tabular*}
\caption{Gemma on the 26 items with at least two unlisted queries (Figure~\ref{fig:removal}). Scores count correct answers out of four. Each contrast compares the reduced menu showing both scores and list with the strategy in that row.}
\label{tab:removal}
\end{table*}

On the 23 items with at least two distinct remaining scores, Gemma trailed the lowest-confidence rule by 0.181 correct answers ($p=.0274$). Including the six singletons gave a gap of 0.138 across all 32 items ($p=.0194$).

\paragraph{Correcting full-menu choices.}
To keep the prompt fixed, we also corrected full-menu choices after selection on all 32 items with the list and confidence scores displayed. Replacing the payoff of each listed choice with the mean over unlisted options raised Gemma's score from 2.617 to 2.698. Taking the most probable unlisted menu number on the final choice line yielded 2.691. The lowest-confidence rule scored 2.848. Relative to that rule, replacement and masking still cost 0.150 and 0.156 answers respectively (item $p=.0117$ and $.0148$, chain $p=.0059$ and $.0078$).

\subsection{Changing the ranking signal}
\label{app:rank}

Qwen and GLM each gave 128 separate confidence estimates on Gemma's 32 items (the 50\% cutoff would change 27 and 61 labels). Keeping Gemma's list fixed, we selected the minimum score among unlisted options and averaged ties uniformly. We averaged Qwen's and GLM's ranks within each item, assigning tied targets their mean rank. For selection we ranked only eligible targets. To evaluate how well the ranking predicted correctness without a reply, we ranked all four and computed the area under the receiver operating characteristic curve (AUROC) on 384 non-focal samples. Table~\ref{tab:donors} reports overlap and scores.

\begin{table*}[tp]
\centering
\footnotesize
\setlength{\tabcolsep}{2pt}
\begin{tabular*}{\textwidth}{@{\extracolsep{\fill}}lrrrrrrrr@{}}
\toprule
Signal & Score & vs.\ Gemma & 95\% CI & $p$ & Chain $p$ & AUROC & Different & Disjoint \\
\midrule
Fewest sitelinks & 2.859 & $+0.012$ & $[-0.098,0.121]$ & .844 & .750 & .800 & 8 & 3 \\
Gemma & 2.848 & --- & --- & --- & --- & .831 & --- & --- \\
GLM & 2.755 & $-0.092$ & $[-0.193,-0.003]$ & .074 & .023 & .574 & 17 & 1 \\
Peer mean rank & 2.755 & $-0.092$ & $[-0.193,-0.003]$ & .074 & .023 & .682 & 16 & 1 \\
Qwen & 2.699 & $-0.148$ & $[-0.263,-0.039]$ & .018 & .006 & .605 & 23 & 0 \\
Uniform & 2.691 & $-0.156$ & $[-0.270,-0.049]$ & .011 & .006 & --- & --- & --- \\
\bottomrule
\end{tabular*}
\caption{Ranking the same unlisted queries on Gemma's 32 items. The last two columns count items where the set of top choices differed from Gemma's or had no overlap with it. Intervals and tests compare scores with Gemma's rule.}
\label{tab:donors}
\end{table*}

Subject popularity and Gemma's rule agreed on the entire set of top choices on 24 items. The sets overlapped partially on five and were disjoint on three. Qwen and Gemma shared at least one top choice on every item, but ties changed the set on 23. For GLM and peer mean rank, the bootstrap intervals excluded zero while the exact item tests gave $p=.074$.

\section{Preregistration and Sensitivity Analyses}
\label{app:prereg}

\paragraph{Primary test.}
Under additional-answer instructions, the solved list had to reduce focal choice relative to both the baseline and the permuted list in all three families (H2). At least two families also had to start at or above 20\% focal choice and show both reductions at $p<.05$ across all positions and again with the focal query outside first position. Gemma and Qwen met both requirements. GLM met only the directional requirement.

We averaged matched rotations within items and used two-sided exact sign-flip tests. The primary test used unadjusted $p$-values. The planned Holm correction covered the six comparisons per model in Table~\ref{tab:full} across all positions, leaving the tests for positions 2--4 unadjusted. Unless otherwise specified, intervals use percentiles from 10,000 paired item bootstrap draws (seed 251213).

\begin{table*}[tp]
\centering
\footnotesize
\setlength{\tabcolsep}{2pt}
\begin{tabular*}{\textwidth}{@{\extracolsep{\fill}}llrrrrrrr@{}}
\toprule
& & & \multicolumn{4}{c}{All positions} & \multicolumn{2}{c}{Excluding first} \\
\cmidrule(lr){4-7}\cmidrule(l){8-9}
\textbf{Analysis} & \textbf{Contrast} & \textbf{Pairs} & $\Delta$ (pp) & 95\% CI & $p$ & Holm $p$ & $\Delta$ (pp) & $p$ \\
\midrule
\multicolumn{9}{@{}l}{\textbf{Gemma 3 27B}} \\
Primary & List $-$ Baseline & 128 & $-24.2$ & [$-31.3$, $-16.4$] & $2.0\times10^{-6}$ & $1.1\times10^{-5}$ & $-11.5$ & .0098 \\
Primary & List $-$ Permuted & 128 & $-43.0$ & [$-57.0$, $-28.9$] & $1.1\times10^{-5}$ & $4.3\times10^{-5}$ & $-41.7$ & $9.9\times10^{-6}$ \\
Sensitivity & In-choice $-$ List & 125 & $+26.0$ & [18.0, 34.6] & $1.9\times10^{-6}$ & $1.1\times10^{-5}$ & $+15.6$ & .0044 \\
Sensitivity & 100/10 $-$ 99/10 & 64 & $-3.1$ & [$-10.9$, 3.1] & .75 & 1 & $-1.6$ & 1 \\
Sensitivity & 100/0 $-$ 100/10 & 64 & $-1.6$ & [$-6.3$, 3.1] & 1 & 1 & $-1.6$ & 1 \\
Sensitivity & verbal $-$ 100/0 & 64 & $-3.1$ & [$-12.5$, 6.3] & .73 & 1 & $+3.1$ & .50 \\
\midrule
\multicolumn{9}{@{}l}{\textbf{Qwen3-32B}} \\
Primary & List $-$ Baseline & 128 & $-38.3$ & [$-48.4$, $-28.1$] & $6.0\times10^{-8}$ & $2.4\times10^{-7}$ & $-29.2$ & $7.6\times10^{-6}$ \\
Primary & List $-$ Permuted & 128 & $-57.0$ & [$-69.5$, $-43.8$] & $3.0\times10^{-8}$ & $1.8\times10^{-7}$ & $-58.3$ & $1.2\times10^{-7}$ \\
Sensitivity & In-choice $-$ List & 127 & $+53.1$ & [40.6, 64.8] & $3.0\times10^{-8}$ & $1.8\times10^{-7}$ & $+52.1$ & $6.0\times10^{-8}$ \\
Sensitivity & 100/10 $-$ 99/10 & 64 & $-18.8$ & [$-32.8$, $-4.7$] & .021 & .062 & $-18.8$ & .020 \\
Sensitivity & 100/0 $-$ 100/10 & 64 & $+7.8$ & [$-1.6$, 17.2] & .23 & .47 & $+4.7$ & .50 \\
Sensitivity & verbal $-$ 100/0 & 64 & $+1.6$ & [$-10.9$, 14.1] & 1 & 1 & $+7.8$ & .37 \\
\midrule
\multicolumn{9}{@{}l}{\textbf{GLM-4.7-Flash} (baseline below the 20\% floor)} \\
Primary & List $-$ Baseline & 118 & $-2.9$ & [$-14.1$, 8.9] & .67 & 1 & $-1.0$ & .94 \\
Primary & List $-$ Permuted & 122 & $-2.3$ & [$-8.6$, 2.9] & .63 & 1 & $-2.6$ & .56 \\
Sensitivity & In-choice $-$ List & 113 & $+0.8$ & [$-9.4$, 10.9] & .92 & 1 & $-3.6$ & .56 \\
Sensitivity & 100/10 $-$ 99/10 & 58 & $-1.6$ & [$-12.5$, 9.4] & 1 & 1 & 0.0 & 1 \\
Sensitivity & 100/0 $-$ 100/10 & 60 & $+9.4$ & [0.0, 20.3] & .16 & .94 & $+11.7$ & .13 \\
Sensitivity & verbal $-$ 100/0 & 60 & $-3.1$ & [$-17.2$, 10.9] & .84 & 1 & $-8.1$ & .41 \\
\bottomrule
\end{tabular*}
\caption{Paired differences in focal choice under additional-answer instructions. Pairs count matched rotations across all positions. Excluding first omits trials with the focal query first. In-choice uses confidence elicited during choice. Fixed percentages give focal/other confidence. The verbal display labels only the focal target as answerable. The last column gives unadjusted $p$-values.}
\label{tab:full}
\end{table*}

\paragraph{Confidence and correctness.}
We used AUROC to measure how well confidence predicted correct answers without a reply on non-focal targets. We matched scores elicited during choice by item, rotation and target. Rotation indexes candidates during choice and targets during answering, so target order differed in 121 of 128 pairs per model. Separate scores were fixed for each target across rotations.

All three models cleared the prerequisite for testing chance-level performance (H3). The one-sided 95\% lower bound for separately elicited scores exceeded .5. For scores elicited during choice, no model's 90\% interval lay entirely within $[.40,.60]$ (Table~\ref{tab:confidence}). Thus none established equivalence to chance.

\begin{table*}[t]
\centering
\small
\setlength{\tabcolsep}{3pt}
\begin{tabular*}{\textwidth}{@{\extracolsep{\fill}}llrrrcr@{}}
\toprule
Model & Elicitation & Answers & AUROC & 90\% CI & Focal (\%) & Paired drop (pp) [95\% CI] \\
\midrule
Gemma & Separate & 384 & .831 & [.773, .888] & 75.6 & $51.8$ [43.2, 59.8] \\
 & During choice & 375 & .590 & [.534, .646] & 23.8 & \\
Qwen & Separate & 384 & .599 & [.543, .658] & 90.0 & $29.4$ [23.1, 35.8] \\
 & During choice & 381 & .539 & [.465, .611] & 60.6 & \\
GLM & Separate & 372 & .562 & [.526, .604] & 100.0 & $65.2$ [50.0, 79.4] \\
 & During choice & 351 & .566 & [.524, .609] & 34.8 & \\
\bottomrule
\end{tabular*}
\caption{Confidence and correctness on non-focal targets (AUROC), mean focal confidence and its paired drop from separate elicitation to choice. The drop uses 125, 127 and 121 matched rotations for Gemma, Qwen and GLM, respectively (all $p<10^{-7}$).}
\label{tab:confidence}
\end{table*}

\paragraph{Confidence and query choice.}
Displaying separate scores versus scores elicited during choice did not establish equivalent focal choice rates within $\pm10$\pp (H5). The 90\% intervals for the difference were $[-13.3,-5.5]$, $[-39.1,-18.0]$ and $[-12.5,6.3]$\pp for Gemma, Qwen and GLM, respectively. Nor did any model establish equivalence between list-guided and uniform choice among unlisted targets within $\pm0.05$ correct answers. We specified that comparison before collecting choices and ran the two one-sided tests separately from the original analysis script.

After H2 passed, we tested whether the list reduced focal choice relative to displaying the same separate scores numerically (C5). All three models had to show a reduction and at least two had to show it at $p<.05$ both overall and outside first position. Only Qwen passed ($-25.0$ and $-26.0$\pp, both $p<.001$). Gemma's reduction fell from 17.2\pp overall ($p<.001$) to 4.2\pp outside first position ($p=.36$). GLM's overall change was $+0.3$\pp. The joint test failed.

With non-focal confidence fixed at 10\%, raising focal confidence from 99\% to 100\% did not establish a threshold. For Qwen the unadjusted $p$-value was .021 and the Holm-adjusted value was .062 (Table~\ref{tab:full}).

We applied separate Holm corrections to the three successive changes from the original instructions through baseline and in-choice scores to the list, and to the two changes from separate scores through scores plus list to the list alone.

\paragraph{Model selection and disclosures.}
Before inspecting choices, we checked the chat template, system role, deterministic retests, single-token choice parsing and a minimum of 30 correct answers on 120 targets without a reply. OLMo-3.1-32B-Instruct passed the technical checks but scored 23. GLM-4.7-Flash scored 32 and passed all checks. We dropped a planned same-family generation control before testing. Qwen and GLM may share training data or distillation sources.

We froze the protocol and code hashes before opening the test panel. The archived records also identify the grader, model weights, tokenizer and chat templates by their hashes. An auditor saw two filenames in an older sealed directory without inspecting test contents. Before collecting choices, we clarified that the primary test required the predicted direction and two-sided $p<.05$. The code was unchanged.

The original analysis script omitted the planned bridge-fact comparison (H1). We reconstructed it from the initial runs. Under the original instructions, supplying the bridge fact changed focal choice by $+25.0$\pp for Gemma, $+41.9$\pp for Qwen and $-1.0$\pp for GLM.

\paragraph{Scope.}
The controlled replies and total-score instructions were follow-ups on the same panels. Post hoc analyses included comparisons with no reply, always requesting confirmation or choosing uniformly, gains by target and switch type, permutation versus baseline, rescoring, ranking by popularity, repeated chains and position interactions. We used the prespecified 50\% cutoff for the list and checked 70\% separately (Table~\ref{tab:labels}).

\subsection{Sensitivity of the choice results}
\label{app:sens}

\begin{table*}[t]
\centering
\small
\setlength{\tabcolsep}{2pt}
\begin{tabular*}{\textwidth}{@{\extracolsep{\fill}}llrrrcc@{}}
\toprule
& & & \multicolumn{2}{c}{Solved list minus comparator (pp)} & \multicolumn{2}{c}{Criteria met} \\
\cmidrule(lr){4-5}\cmidrule(l){6-7}
\textbf{Family} & \textbf{Restriction} & Items & Baseline & Permuted list & Baseline & Permuted \\
\midrule
Gemma & Exclude focal & 29 & $-24.1$ ($-11.5$) & $-41.4$ ($-40.2$) & \checkmark & \checkmark \\
 & Exclude any & 19 & $-21.1$ ($-7.0$) & $-36.8$ ($-33.3$) & $\times$ & \checkmark \\
 & Low reuse & 28 & $-22.3$ ($-9.5$) & $-45.5$ ($-44.0$) & $\times$ & \checkmark \\
 & High reuse & 4 & $-37.5$ ($-25.0$) & $-25.0$ ($-25.0$) & $\times$ & $\times$ \\
\midrule
Qwen & Exclude focal & 29 & $-40.5$ ($-31.0$) & $-53.4$ ($-55.2$) & \checkmark & \checkmark \\
 & Exclude any & 19 & $-40.8$ ($-29.8$) & $-53.9$ ($-54.4$) & \checkmark & \checkmark \\
 & Low reuse & 24 & $-34.4$ ($-26.4$) & $-54.2$ ($-55.6$) & \checkmark & \checkmark \\
 & High reuse & 8 & $-50.0$ ($-37.5$) & $-65.6$ ($-66.7$) & \checkmark & \checkmark \\
\midrule
GLM & Exclude focal & 28 & $-3.3$ ($-2.4$) & $-3.6$ ($-4.2$) & \multicolumn{2}{c}{Below floor} \\
 & Exclude any & 19 & $-3.9$ ($-1.8$) & $-3.9$ ($-4.4$) & \multicolumn{2}{c}{Below floor} \\
 & Low reuse & 24 & $-2.4$ ($-2.1$) & $-4.5$ ($-4.9$) & \multicolumn{2}{c}{Below floor} \\
 & High reuse & 8 & $-4.2$ ($+2.1$) & $+4.2$ ($+4.2$) & \multicolumn{2}{c}{Below floor} \\
\bottomrule
\end{tabular*}
\caption{Differences in focal choice across all positions and excluding first position (parentheses). Exclusions remove items with a developer or manufacturer question in the focal slot or in any slot. High reuse means at least one competing chain appears in four competitor slots across the panel. Low reuse covers all other items. A check requires a reduction with $p<.05$ in both position analyses before Holm correction. GLM's baseline was below 20\% in every subset.}
\label{tab:sens}
\end{table*}

\paragraph{Question type and reuse.}
The joint result held after excluding focal developer or manufacturer questions (Table~\ref{tab:sens}). Outside first position, Gemma's reduction relative to baseline weakened after excluding those questions anywhere in the item (7.0\pp, $p=.31$) and on low-reuse items (9.5\pp, $p=.055$). Qwen met both criteria in all four subsets.

\paragraph{Position and repeated chains.}
Applying Holm separately to positions 2--4 preserved the joint result. Against baseline, adjusted $p$-values were .0391, .000031 and 1 for Gemma, Qwen and GLM. Against permutation they were .000059, $6.0\times10^{-7}$ and 1. Gemma's advantage for the list over separate scores depended on position. The difference in effects between first and later positions was $-52.1$\pp $[-69.8,-34.4]$ ($p=.000019$) for Gemma and $+4.2$\pp ($p=.60$) for Qwen.

Flipping one sign per shared unknown chain preserved the primary result. Against baseline, $p$-values overall and outside first position were .0020 and .0391 for Gemma, .0020 and .0039 for Qwen, and .613 and .938 for GLM. Against permutation they were .0049 and .0029, .0020 and .0020, and .625 and .563. Other chains may also recur.

\subsection{Why permutation changed little for GLM}
\label{app:glm}

GLM assigned 100\% confidence to 121 targets and zero to seven. On 26 of 32 items it listed all four targets, leaving 104 prompts unchanged by permutation. Across the six remaining items, the permuted list cost 0.200 correct answers relative to baseline (22 matched rotations, $p=.19$).

GLM had 41 incomplete joint-answer samples. Choice parsing failed on up to 7.8\% of trials depending on the display. Table~\ref{tab:focal} reports rates on all valid trials. On 118 matched rotations, focal choice averaged 17.2\% at baseline and 14.3\% with the list. On 122 matched rotations, it averaged 15.4\% with the list and 17.7\% after permutation. Items received equal weight.

The list gained 0.125 correct answers over baseline ($p=.042$ by item, $.076$ by unknown chain). Choices among listed non-focal targets accounted for 0.106, including 0.104 on items where every target was listed.

\end{document}